\documentclass[letterpaper,journal]{IEEEtran}
\usepackage{amsmath,amsfonts}
\usepackage{algorithm}
\usepackage{array}
\usepackage{graphicx}
\usepackage[caption=false,font=footnotesize]{subfig}
\usepackage{textcomp}
\usepackage{stfloats}
\usepackage{url}
\usepackage{verbatim}
\usepackage{cite}
\usepackage{xcolor}
\usepackage{makecell}
\usepackage{booktabs}
\usepackage{pifont}
\usepackage{multirow}
\usepackage{tikz}
\newcommand\submittedtext{%
  \footnotesize{This work has been submitted to the IEEE for possible publication. Copyright may be transferred without notice, after which this version may no longer be accessible.}}

\newcommand\submittednotice{%
\begin{tikzpicture}[remember picture,overlay]
\node[anchor=south,yshift=10pt] at (current page.south) {\fbox{\parbox{\dimexpr0.65\textwidth-\fboxsep-\fboxrule\relax}{\submittedtext}}};
\end{tikzpicture}%
}

\begin{document}

\title{ZETA-NAV: Zero-Shot Traversability-Aware Navigation for Uncertain Off-Road Environments}
\author{Anonymous Authors}

\author{Karthik Nambiar, Ayushman Saha, Deepanshu Raj and Sujit P B
% {\small Department of Electrical Engineering and Computer Science, IISER Bhopal}%
% \thanks{*This work was not supported by any organization}
\thanks{The authors are with the Department of Electrical Engineering and Computer Science, Indian Institute of Science Education and Research Bhopal, India{\tt\small \{karthik23, ayushmansaha23, deepanshu23, sujit\}@iiserb.ac.in}}
% \thanks{$^{1}$Karthik Nambiar, Ayushman Saha, Deepanshu Raj and Sujit P B is with Department of Electrical Engineering and Computer Science, Indian Institute of Science Education and Research Bhopal, India{\tt\small \{karthik23, ayushmansaha23, deepanshu23, sujit\}@iiserb.ac.in}}%
}

\maketitle
\submittednotice
\begin{abstract}
Reliable traversability estimation is challenging in off-road environments due to varying terrain conditions and previously unseen obstacles appearing during navigation. This paper presents ZETA-NAV, a zero-shot traversability-aware navigation framework that combines a vision-language model (VLM) with open-vocabulary semantic segmentation to estimate terrain traversability without domain-specific training. The VLM identifies terrain categories and traversability priors, which are localized using open-vocabulary segmentation and combined with LiDAR observations to build navigation costmaps. An uncertainty-driven feedback mechanism monitors the planned path and re-queries the VLM when uncertain regions are detected. The terrain vocabulary is updated with newly identified categories during navigation. ZETA-NAV is evaluated against five baselines in six off-road simulation environments with 150 trials per method. It achieves 100\% success, zero collisions and 0.95 VLM re-queries per run, reducing VLM re-queries by 90.2\% compared to fixed-interval querying. Ablation results show that segmentation quality, consistency of VLM predictions, and retention of previous terrain priors all affect navigation performance. Real-world experiments further demonstrate collision-free navigation using onboard RGB camera and LiDAR sensors.
\end{abstract}

\section{Introduction}

Autonomous navigation in off-road environments is challenging due to diverse and unstructured terrain. A robot may encounter grass, bushes, soil, rocks, mud, water, and fallen vegetation, each with different effects on traversability. Unlike structured roads, off-road environments lack clear boundaries and lane markings, making reliable traversability estimation essential.

Existing methods mainly rely on geometric information from LiDAR or depth sensors to estimate properties such as height, slope, and roughness~\cite{8460731, Ahtiainen, xue2023traversability}. However, they struggle to distinguish terrain types with similar geometry but different physical properties~\cite{shaban2022semantic, jeon2024follow}. For example, a water puddle and the surrounding dirt road may have similar geometric profiles but substantially different traversability. Geometry alone also provides limited semantic and contextual understanding of environmental obstacles, making it insufficient for diverse off-road navigation.

Learning-based approaches incorporate visual semantics to address these limitations. Supervised semantic segmentation classifies terrain in camera images and associates each category with a traversability cost~\cite{guan2022ga, viswanath2021offseg}. However, their semantic vocabulary is limited to the categories represented in the training data, and changes in terrain, geography, season, and weather can introduce domain shifts that degrade performance~\cite{seo2023learning, bu2025self}. Self-supervised methods reduce the dependence on manually annotated terrain data by learning terrain representations from unconstrained robot experience~\cite{sterling, vstrong, wildvisual}. Nevertheless, these methods generally require observations from the target environment for adaptation. Thus, reliable traversability estimation in previously unseen environments without domain-specific training or adaptation remains challenging.

Vision-language models (VLMs) provide an alternative by identifying terrain categories from camera observations through open-ended language reasoning. CoNVOI~\cite{convoi} uses VLM reasoning to select context-aware navigation behaviors, but does not produce a dense traversability representation. When combined with open-vocabulary semantic segmentation (OVSS), VLM-identified categories can be localized at the pixel level~\cite{radford2021learning,luddecke2022image,lai2024lisa,zhang2026evf}, but they still need to be converted into spatial traversability estimates for planning. Moreover, a vocabulary generated at mission start may miss obstacles that appear later during navigation. AnyTraverse~\cite{sahu2025anytraverse} relies on human operator feedback to incorporate such terrain, requiring intervention during deployment, while periodic VLM re-querying increases computation and can delay obstacle detection. Uncertainty-triggered querying has been explored for LLM-based task planning~\cite{ren2023robots}, but deciding when to re-query a VLM based on uncertainty along the planned path has received limited attention in traversability-aware navigation.

Moreover, deploying VLM-based semantic reasoning on autonomous robots poses a practical computational challenge. Unlike cloud-based systems, off-road robots must perform perception and semantic reasoning on resource-constrained onboard hardware, where repeated VLM inference can cause high latency and computational cost. In addition, reliable internet connectivity cannot be assumed during deployment. Thus, practical open-vocabulary navigation requires balancing semantic generalization with the computational constraints of onboard inference.

To address these limitations, we propose ZETA-NAV, a zero-shot traversability-aware navigation framework that integrates VLM-based terrain reasoning, OVSS, LiDAR-based costmaps, and uncertainty-driven semantic feedback. The framework constructs a traversability representation from RGB camera and LiDAR observations and adaptively updates it during navigation when semantic uncertainty affects the planned path.
The main contributions are:
\begin{itemize}
\item A zero-shot traversability-aware navigation framework that combines VLM terrain reasoning and OVSS without domain-specific training.
\item An uncertainty-driven semantic feedback mechanism that triggers VLM re-querying only when uncertain regions affect the planned path, enabling online adaptation to previously unseen terrain.
\item A controlled evaluation against five baselines across six off-road simulation environments, together with ablations of VLM and segmentation models and semantic label memory.
\item A real-world deployment on a ground robot equipped with RGB camera and LiDAR sensors, demonstrating collision-free navigation.
\end{itemize}

\section{Methodology}
\label{sec:methodology}
\begin{figure*}
    \centering
    \includegraphics[width=\textwidth]{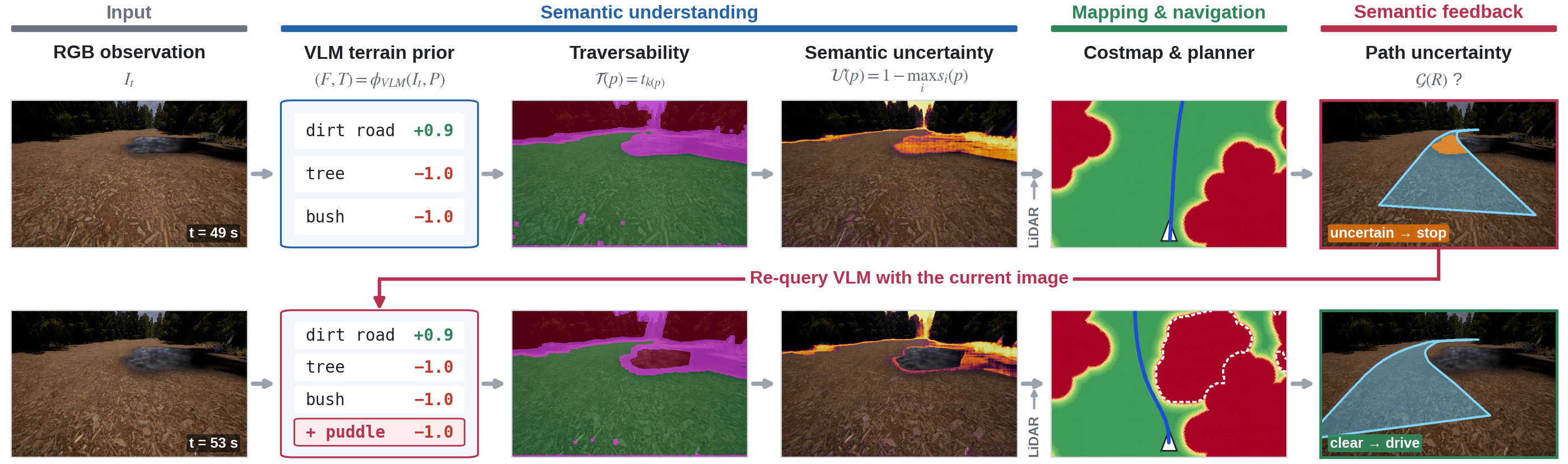}
    \caption{\textbf{Overview of ZETA-NAV.} It consists of three stages: semantic understanding, mapping and navigation, semantic feedback. A VLM identifies terrain categories and assigns traversability priors, which are used by an open-vocabulary segmentation pipeline to generate pixel-wise traversability and semantic uncertainty maps. The traversability map is projected onto the LiDAR point cloud to construct a navigation costmap. An uncertainty-driven feedback mechanism triggers semantic re-querying when significant uncertain regions overlap the planned path.}
    \label{fig:pipeline}
\end{figure*}

ZETA-NAV comprises three stages—semantic understanding, mapping and navigation, and semantic feedback, as shown in Fig.~\ref{fig:pipeline}.
\subsection{Semantic Understanding}
\label{sec:semantic_understanding}
This stage estimates terrain traversability from the current RGB observation. It consists of three components: VLM-based terrain prior generation, open-vocabulary traversability estimation, and semantic uncertainty estimation.

\subsubsection{VLM Terrain Prior}
\label{sec:vlm_terrain_prior}
This module identifies terrain categories relevant to navigation and assigns corresponding traversability priors. Given an RGB observation $I_t$ at time $t$, a VLM $\phi_{\mathrm{VLM}}(\cdot)$ is queried with an instruction prompt $P$:
\begin{equation}
    (F,T)=\phi_{\mathrm{VLM}}(I_t,P),
\end{equation}
where $F=\{f_1,f_2,\ldots,f_n\}$ denotes the identified terrain categories, and $T=\{t_1,t_2,\ldots,t_n\}$ contains their corresponding traversability priors, with $t_i \in[-1,1]$. A score of $-1$ represents untraversable terrain, $0$ denotes terrain that is passable with difficulty, and $1$ indicates highly traversable terrain. The identified categories are used as text prompts for open-vocabulary segmentation, while their associated traversability priors are used to estimate terrain traversability. These estimates are then converted into navigation costs during costmap generation.

\subsubsection{Traversability}
\label{sec:traversability}

The traversability module employs open-vocabulary semantic segmentation to localize the terrain categories identified by the VLM at the pixel level. Given the RGB observation $I_t$ and the terrain category set $F$, the segmentation pipeline $\phi_{\mathrm{OVSS}}(\cdot)$ generates category-wise logit maps:
\begin{equation}
    L=\phi_{\mathrm{OVSS}}(I_t,F),
\end{equation}
where $L=\{l_1,l_2,\ldots,l_n\}$ contains the segmentation logits corresponding to the $n$ terrain categories, and $l_i$ represents the logit map associated with category $f_i$. The category-wise confidence at each pixel $p$ is obtained by applying the sigmoid function $s_i(p)=\sigma(l_i(p))$.
The terrain category at each pixel $k(p)$ is determined by selecting the category with the highest segmentation confidence:
\begin{equation}
    k(p)=\arg\max_{i \in \{1, \dots, n\}} s_i(p).
\end{equation}
The pixel-wise traversability map $\mathcal{T}$ is generated by assigning the traversability prior associated with the selected terrain category:
\begin{equation}
    \mathcal{T}(p)=t_{k(p)},
\end{equation}
where $t_{k(p)}$ denotes the VLM-derived traversability prior corresponding to category $f_{k(p)}$.

\subsubsection{Semantic Uncertainty}
\label{sec:semantic_uncertainty}
The semantic uncertainty module identifies image regions where the segmentation model cannot confidently associate pixels with the terrain categories provided by the VLM. Given the category-wise segmentation confidence maps $s_i(p)$, the semantic uncertainty $U(p)$ at each pixel $p$ is calculated as the complement of the maximum confidence across all terrain categories:
\begin{equation}
    U(p)=1-\max_{i\in\{1,\ldots,n\}} s_i(p),
\end{equation}
where $U(p)\in[0,1]$. Higher values indicate lower confidence in the predicted terrain category.
A binary unknown-region mask is obtained by thresholding $U(p)$ at $\tau_u$ and subsequently dilated by radius $r$ pixels to include spatially adjacent uncertain pixels:
\begin{equation}
M_u(p)=
\begin{cases}
1, & U(p)>\tau_u,\\
0, & \text{otherwise}.
\end{cases}
\qquad
\widetilde{M}_u=\operatorname{Dilate}(M_u,r).
\end{equation}
The resulting mask $\widetilde{M}_u$ identifies regions not confidently assigned to the current terrain vocabulary and their immediate neighborhood.

\subsection{Mapping and Navigation}
\label{sec:mapping_navigation}

Using the camera--LiDAR calibration, traversability values are transferred from image pixels to the corresponding LiDAR points. The points are then projected onto a spatial grid to construct the traversability costmap $\mathcal{C}$. Cells associated with non-traversable terrain are marked as obstacles, whereas uncertain regions are initially treated as traversable and can be updated through semantic feedback. Semantic uncertainty is not directly added to the costmap and is instead handled by the path-conditioned semantic feedback mechanism.
The resulting costmap $\mathcal{C}$ is provided to a Hybrid-A* planner~\cite{dolgov2010path} to generate a kinematically feasible path from the current pose to the goal. A Regulated Pure Pursuit controller~\cite{macenski2023regulated} then tracks the path and computes the vehicle control commands.

\subsection{Semantic Feedback}
\label{sec:semantic_feedback}
The semantic feedback stage updates the semantic understanding when uncertain terrain regions are detected along the planned trajectory. Instead of continuously querying the VLM, ZETA-NAV evaluates semantic uncertainty within the planned vehicle corridor. At each navigation update, the planned path is expanded to a corridor of width $w$\,m by offsetting the path by $\pm w/2$ on both sides, and the resulting corridor is projected onto the current RGB image to obtain the region $\mathcal{R}$. Let $n=\left|\{p\in\mathcal{R}:U(p)>\tau_u\}\right|$ be the number of pixels in $\mathcal{R}$ with uncertainty above $\tau_u$, $\rho_u=n/|\mathcal{R}|$ denote their proportion and  $A$ be the area of the largest connected component of these uncertain pixels. A semantic re-query is triggered only when all three conditions are satisfied:
\begin{equation}
\mathcal{G}(\mathcal{R})=
\begin{cases}
1, & n\geq N_{\min},\quad
\rho_u\geq\rho_{\min},\quad
A\geq A_{\min},\\
0, & \text{otherwise}.
\end{cases}
\end{equation}
The three conditions prevent isolated uncertain pixels and small segmentation artifacts from triggering a re-query. When $\mathcal{G}(\mathcal{R})=1$, the vehicle stops, and the VLM is queried using the current observation together with the previously generated terrain categories and traversability priors. The prompt instructs the VLM to retain the existing categories and priors while identifying additional terrain categories in the uncertain region. The corresponding traversability priors are then updated, with newly returned priors replacing those of repeated categories. The updated semantic representation is used to recompute the traversability map before navigation resumes.
\section{Experimental Setup} \label{experimental setup}

\subsection{Simulation Environment}
\label{sec:simulation_environment}
\begin{figure}
    \centering
    \subfloat[]{%
        \includegraphics[width=0.33\columnwidth]{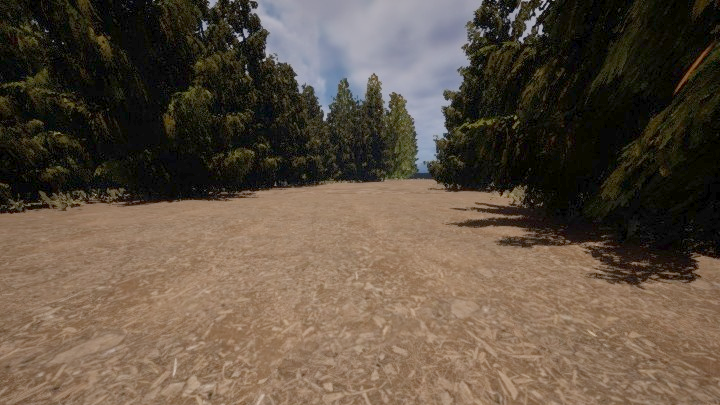}}
    \hfill
    \subfloat[]{%
        \includegraphics[width=0.33\columnwidth]{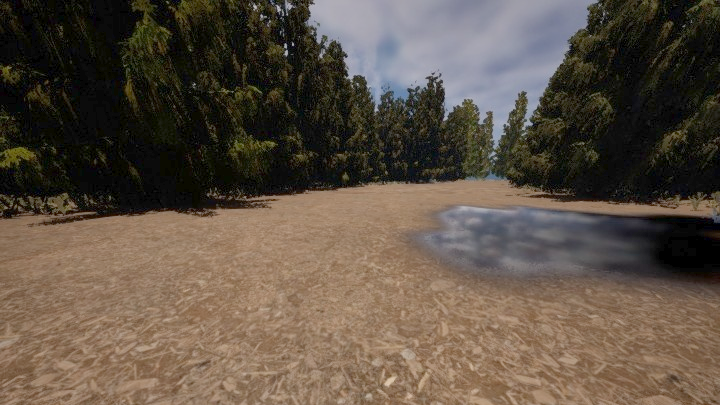}}
    \hfill
    \subfloat[]{%
        \includegraphics[width=0.33\columnwidth]{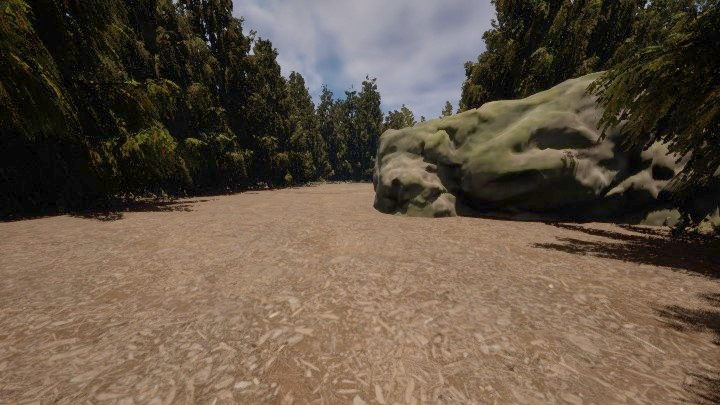}}
    \hfill
    \subfloat[]{%
        \includegraphics[width=0.33\columnwidth]{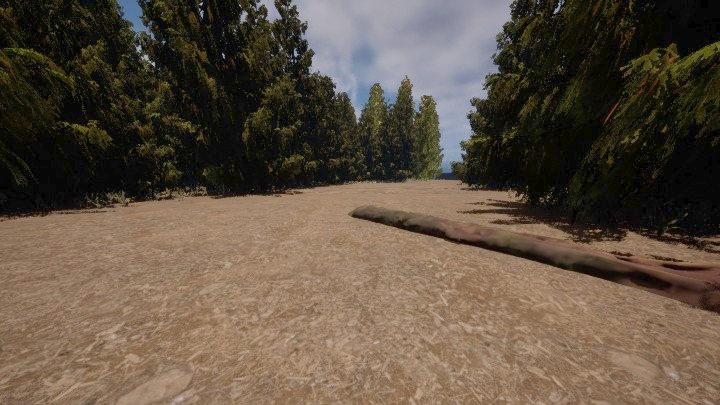}}
    \hfill
    \subfloat[]{%
        \includegraphics[width=0.33\columnwidth]{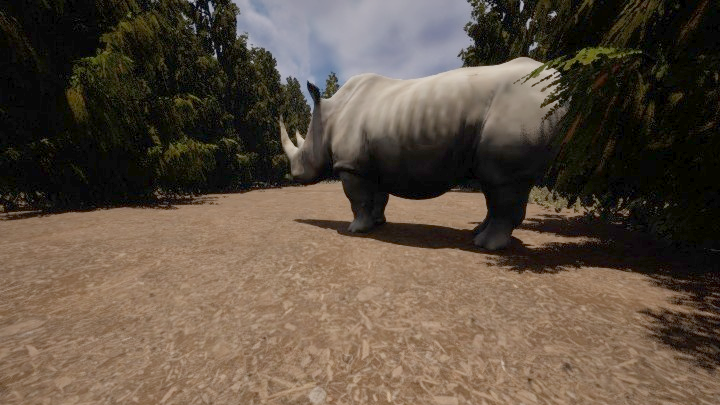}}
    \hfill
    \subfloat[]{%
        \includegraphics[width=0.33\columnwidth]{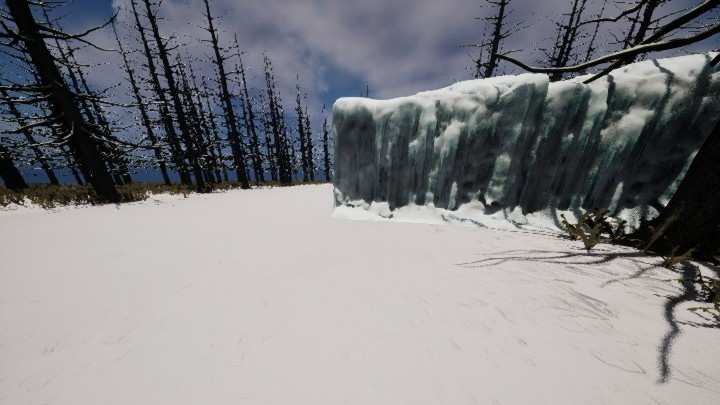}}

    \caption{Off-road simulation scenarios used for evaluation: (a) unobstructed terrain, (b) water puddle, (c) rock obstacle, (d) fallen tree, (e) rhinoceros, and (f) snow-covered terrain with an ice cliff.}
    \label{fig:simulation}
\end{figure}

\begin{figure}
\centering
\subfloat[]{\includegraphics[width=0.47\columnwidth]{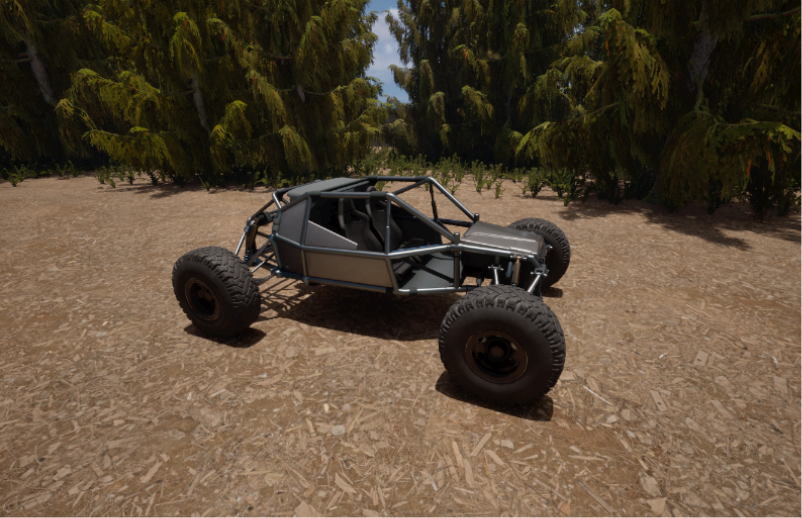}}
\hfill
\subfloat[]{\includegraphics[width=0.47\columnwidth]{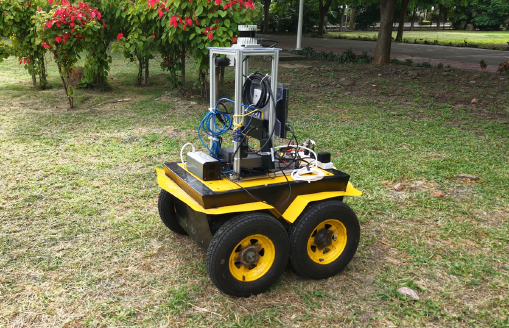}}
\caption{Vehicles used for evaluation: (a) ATV in the Unreal Engine. (b) Ground vehicle used for outdoor field experiments.}
\label{fig:vehicle}
\end{figure}

We use a high-fidelity Unreal Engine 5.4~\cite{unreal} simulator with an ATV equipped with an RGB camera with a resolution of $800\times800$\,pixels and 32-channel LiDAR, as shown in Fig.~\ref{fig:vehicle}(a). The simulator provides diverse terrain types as shown in Fig.~\ref{fig:simulation}. Ground-truth odometry is used for localization, while navigation is implemented using ROS~2 and Nav2. The semantic feedback parameters were fixed across all simulation experiments, with $w=3.2$\,m, $r=5$\,pixels, $\tau_u=0.45$, $N_{\min}=3000$, $\rho_{\min}=0.03$, and $A_{\min}=2000$\,pixels$^2$. The ATV has a minimum turning radius of $5.4$\,m, a wheelbase of $3$\,m, and a maximum speed of $2.5$\,m/s.
\subsection{Real-World Experiments}
\label{sec:real_world_experiments}
ZETA-NAV is deployed on a differential-drive autonomous ground vehicle (as shown in Fig.~\ref{fig:vehicle}(b)) equipped with a forward-facing FLIR Firefly S RGB camera with a resolution of 1440$\times$1080\,pixels and an Ouster OS1-32 LiDAR, both operating at 10\,Hz. The perception and reasoning pipeline runs on two NVIDIA Jetson AGX Orin modules. Robot localization is provided by LiDAR-inertial odometry using RKO-LIO~\cite{rko-lio}. The vehicle uses its existing onboard PID controller~\cite{astrom2005advanced} to compute the control commands. The maximum speed of the real vehicle is limited to 2\,m/s with path width $w=0.8$\,m. $N_{min}$ and $A_{min}$ are set to 7000\,pixels and 3000\,pixels$^2$, respectively, while all other experimental parameters are identical to those described in Section~\ref{sec:simulation_environment}.
\subsection{Baselines}
\label{sec:baselines}
ZETA-NAV is compared against five baseline methods covering geometric navigation, supervised semantic segmentation, fixed semantic vocabularies, and different VLM querying strategies. The methods are summarized below:

\subsubsection{B0--Geometric}
This baseline uses only LiDAR geometry through the Nav2 obstacle layer. LiDAR points with height in the range of 0.3--2.5\,m above ground are treated as obstacles, with no semantic or VLM information.

\subsubsection{B1--Supervised Semantic Segmentation (GOOSE)}
This baseline uses DDRNet-39~\cite{pan2022deep} pretrained on the GOOSE-2D dataset~\cite{goose}, with 64 predefined terrain classes. The classes are assigned traversability priors of $+1.0$, $+0.4$, or $-1.0$ for readily traversable, challenging, and non-traversable terrain, respectively. The resulting traversability map is projected onto the LiDAR points for costmap generation.

\subsubsection{B2--Fixed Vocabulary}
This baseline uses the same open-vocabulary segmentation and costmap pipeline as ZETA-NAV, but with a predefined, map-specific set of terrain categories and traversability priors that remain fixed throughout navigation.

\subsubsection{B3--Cold-start VLM}
This baseline uses the VLM and open-vocabulary segmentation pipeline but disables semantic feedback. The VLM is queried once at mission start to generate terrain categories and traversability priors, which remain unchanged throughout the mission.

\subsubsection{B4--Fixed-interval Re-query}
This baseline replaces uncertainty-driven feedback with VLM queries at fixed $10$\,s intervals. The vehicle continues navigating during queries, and the returned semantic information is incorporated into the terrain representation for subsequent segmentation and costmap generation.
\section{Results and Analysis}
\label{sec:results}
\begin{figure*}
    \centering
    \includegraphics[width=0.98\textwidth]{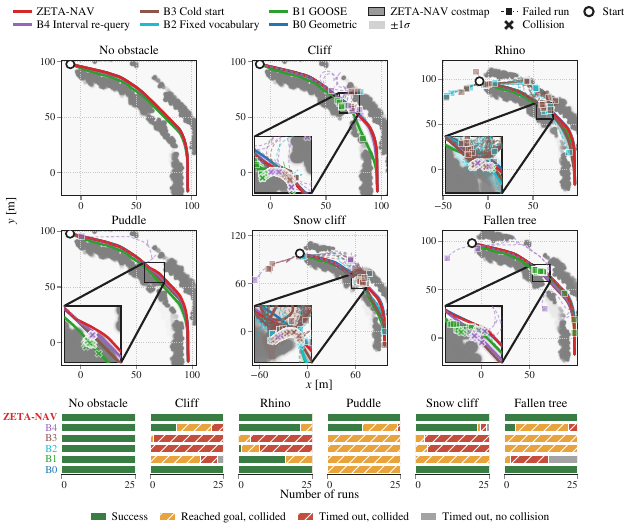}
    \caption{\textbf{Navigation trajectories and outcomes across six maps.} Top: Trajectories for up to 25 runs per method. Solid lines show the mean successful path with $\pm1\sigma$ lateral variation; dashed lines show failed runs, crosses mark collisions, and the grey background shows the ZETA-NAV costmap. Bottom: Outcomes of the 25 trials per method, classified as success, goal reached with collision, timed out with collision, or timed out without collision.}
    \label{fig:baseline_comparison}
\end{figure*}
Each method is evaluated on the six simulation maps shown in Fig.~\ref{fig:simulation} with 25 trials per map for each baseline. All trials within a map use the same initial pose, goal location, and obstacle configuration to ensure a controlled comparison across methods. Nevertheless, the system experiences small variations in sensor observations across trials due to the simulation and environment dynamics. Multiple independent trials are therefore performed for each map to assess the robustness and repeatability of the navigation method and to reduce the likelihood that the reported performance is attributable to a particularly favorable observation sequence. ZETA-NAV, B3, and B4 use Qwen3.5-4B~\cite{qwen3.5} with Grounded-SAM~\cite{ren2024grounded}, B2 uses Grounded-SAM~\cite{ren2024grounded} with a fixed map-specific vocabulary, B0 uses geometric perception, and B1 uses GOOSE. A trial is successful if the vehicle reaches the goal without any collision. We report success rate and run-level collision rate, along with the average number of VLM re-queries and recovery attempts. The run-level collision rate is the fraction of trials in which the vehicle experiences at least one collision during the trial, regardless of whether it reaches the goal. Results are summarized in Table~\ref{tab:main}, with trajectories and outcomes shown in Fig.~\ref{fig:baseline_comparison}.
\subsection{Navigation Performance}
\label{sec:navigation_performance}
ZETA-NAV achieves 100\% success across all 150 trials without collisions (Table~\ref{tab:main}). B0 and B4 achieve success rates of 0.83 and 0.61, respectively, while B1--B3 achieve only 0.17--0.27. All methods succeed in the No obstacle environment, with most failures occurring in the five obstacle environments shown in Fig.~\ref{fig:baseline_comparison}. B0 fails all puddle trials because LiDAR geometry cannot distinguish the flat water surface from the surrounding terrain. B1 also struggles with obstacles not well represented by its fixed training classes, while B2 and B3 can fail when encountered obstacles are absent from their initial terrain vocabularies.
In contrast, ZETA-NAV detects uncertain regions along the planned path and updates its terrain vocabulary through VLM re-querying. This allows the planner to generate alternative paths around newly identified obstacles. For example, B1 times out in 23 of 25 fallen tree map trials, including 10 trials where the vehicle stops before the obstacle without collision. Overall, ZETA-NAV avoids both collision and repeated planner failures by updating the semantic representation when required.
\begin{table}
\centering
\caption{Navigation results across six simulation maps.}
\label{tab:main}
\setlength{\tabcolsep}{2pt}
\begin{tabular}{lcccc}
\toprule
Method & Success$\uparrow$ & Collision rate$\downarrow$ & Re-queries$\downarrow$ & Recoveries$\downarrow$ \\
\midrule
B0 Geometric       & 0.83 & 0.17 & 0.00 & 0.00 \\
B1 GOOSE           & 0.27 & 0.65 & 0.00 & 7.19 \\
B2 Fixed vocabulary& 0.17 & 0.83 & 0.00 & 5.35 \\
B3 Cold-start VLM  & 0.17 & 0.83 & 0.00 & 5.74 \\
B4 Fixed-interval  & 0.61 & 0.38 & 9.67 & 2.25 \\
\midrule
ZETA-NAV (ours)    & \textbf{1.00} & \textbf{0.00} & \textbf{0.95} & \textbf{0.32} \\
\bottomrule
\end{tabular}
\end{table}

\subsection{Semantic Updates and Recoveries}
ZETA-NAV requires only 0.95 VLM re-queries per trial, compared to 9.67 for B4, reducing VLM re-queries by 90.2\% (Table~\ref{tab:main}). ZETA-NAV performs no re-queries in the No obstacle environment and 1.04--1.32 re-queries per trial in the five obstacle environments. In contrast, B4 queries the VLM at fixed intervals regardless of the terrain or uncertainty. ZETA-NAV also requires only 0.32 Nav2 recovery attempts per trial, compared to 5.35--7.19 for B1--B3. Overall, ZETA-NAV selectively updates its semantic representation when uncertainty is detected along the planned path. This enables collision-free navigation across all 150 trials while substantially reducing VLM queries and navigation recovery attempts.
\subsection{Real-World Evaluation}\label{sec:real_world}
\begin{figure}
    \centering
    \includegraphics[width=0.96\linewidth]{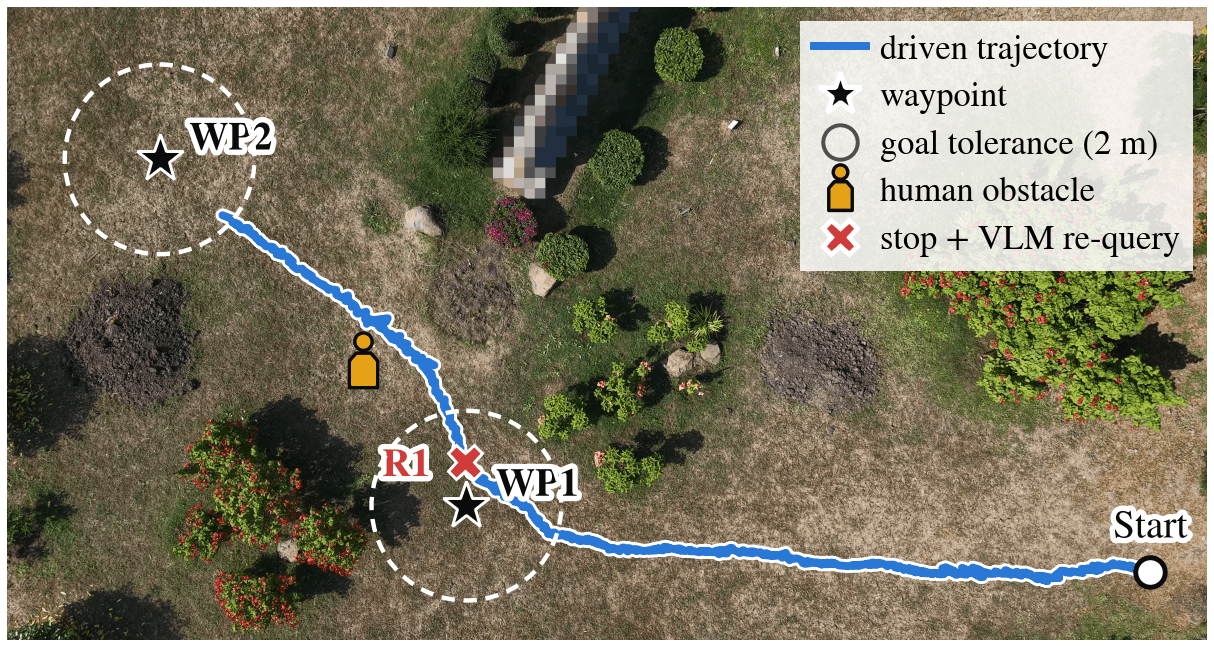}
    \caption{Top-down view of the outdoor field with ZETA-NAV run overlaid.}
    \label{fig:experiment}
\end{figure}

We deployed ZETA-NAV on a differential-drive autonomous ground vehicle equipped with an RGB camera and LiDAR, as described in Section~\ref{sec:real_world_experiments}. The vehicle was assigned a route comprising two waypoints, WP1 and WP2, each with a 2\,m goal tolerance. At the start of the experiment, the VLM generated the terrain categories from the first camera observation. These categories were then used as text prompts for the open-vocabulary segmentation module, with each category assigned a traversability prior. The vehicle then navigated toward WP1. After passing WP1, a person not present in the initial observation entered the vehicle's path. Since the corresponding image region was not associated with any terrain category, it was identified as uncertain. When this region intersected the planned path, the vehicle stopped and triggered a new VLM query at R1. The VLM then added \textit{person} as an obstacle class. The person was then detected as an obstacle in the costmap, enabling the planner to generate an alternative path around the person. The vehicle reached WP2 after traveling 51\,m, with one stop, zero collisions, and no human intervention. The outdoor test field and the resulting vehicle trajectory are shown in Fig.~\ref{fig:experiment}.
\section{Ablation Study}\label{sec:ablation}
\begin{figure*}
    \centering
    \includegraphics[width=0.98\linewidth]{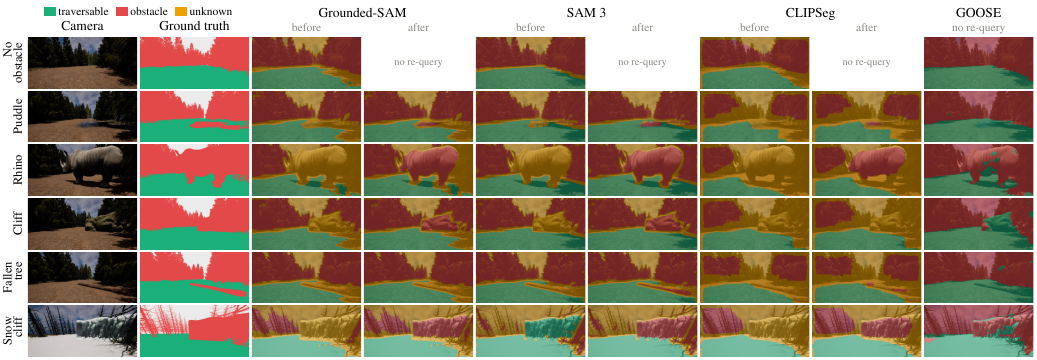}
    \caption{\textbf{Segmentation before and after a VLM re-query.} Each row shows a camera frame before the first uncertainty-triggered re-query in ZETA-NAV, its ground truth, and segmentation results from Grounded-SAM, SAM\,3, and CLIPSeg using identical labels before and after the re-query. In these examples, each re-query adds a map-specific non-traversable terrain label: \textit{puddle}, \textit{rhino}, \textit{boulder}, \textit{log}, or \textit{ice wall}. The new label converts previously unknown regions (amber) into obstacles (red), while GOOSE uses fixed 64-class predictions.}
    \label{fig:qualitative_requery}
\end{figure*}
We conduct an ablation study on three key ZETA-NAV components: the open-vocabulary segmentation model, the VLM, and retention of previous semantic information during VLM re-querying. Each configuration is evaluated on the six simulated maps with 25 trials per map, with results summarized in Table~\ref{tab:ablation}.
\subsection{Effect of Segmentation Backbone}
\label{sec:abl_seg}
With Qwen3.5-4B, Grounded-SAM achieves the highest success rate (1.00), followed by SAM\,3~\cite{carion2026sam} (0.87) and CLIPSeg~\cite{luddecke2022image} (0.69), as shown in Table~\ref{tab:ablation}. Averaged across the three VLMs, Grounded-SAM achieves the highest success rate (0.96), followed by SAM\,3 (0.83) and CLIPSeg (0.59). Fig.~\ref{fig:qualitative_requery} shows that Grounded-SAM better localizes newly identified obstacles after a VLM re-query, producing masks that closely follow their boundaries. In contrast, CLIPSeg often produces coarse masks that include surrounding terrain or miss small and thin obstacles. 
\begin{table}
  \centering
  \footnotesize
  \setlength{\tabcolsep}{1.5pt}
  \caption{vlm $\times$ segmentation model ablation.}
  \label{tab:ablation}
  \begin{tabular}{ccccccc}
    \toprule
    \makecell{Segmentation\\Model} & \makecell{VLM\\(4B param)} & Success$\uparrow$ & \makecell{Collision\\rate$\downarrow$} & Requeries$\downarrow$ & \makecell{Latency\\(s)$\downarrow$} & FPS$\uparrow$ \\
    \midrule
    \multirow{3}{*}{\makecell{Grounded-\\SAM}}
      & Qwen3.5     & \textbf{1.00} & \textbf{0.00} & \textbf{0.95} & 2.84 & 4.6 \\
      & Qwen3-VL    & 0.96 & 0.01 & 1.60 & \textbf{1.95} & 4.7 \\
      & InternVL3.5 & 0.93 & 0.03 & 1.67 & 2.37 & 4.6 \\
    \midrule
    \multirow{3}{*}{SAM\,3}
      & Qwen3.5     & 0.87 & 0.08 & 0.97 & 4.07 & 3.1 \\
      & Qwen3-VL    & 0.87 & 0.10 & 2.52 & 2.04 & 3.4 \\
      & InternVL3.5 & 0.75 & 0.17 & 1.41 & 2.78 & 3.4 \\
    \midrule
    \multirow{3}{*}{CLIPSeg}
      & Qwen3.5     & 0.69 & 0.28 & 1.92 & 3.45 & 24.6 \\
      & Qwen3-VL    & 0.49 & 0.45 & 11.98 & 2.25 & 23.8 \\
      & InternVL3.5 & 0.59 & 0.38 & 2.37 & 2.99 & \textbf{25.4} \\
    \bottomrule
  \end{tabular}
\end{table}
\subsection{Effect of Vision-Language Model}
\label{sec:abl_vlm}
We select three compact VLMs: Qwen3.5-4B, Qwen3-VL-4B~\cite{bai2025qwen3}, and InternVL3.5-4B~\cite{wang2025internvl3}, based on the deployment requirements of off-road autonomous navigation. ZETA-NAV targets resource-constrained onboard hardware such as the NVIDIA Jetson AGX Orin, requiring VLMs that can run locally rather than relying on cloud-based inference. With Grounded-SAM, all achieve success rates above 0.90 (0.93–1.00). Qwen3.5-4B achieves the highest performance and is the only model to complete all 150 trials, while Qwen3-VL-4B and InternVL3.5-4B record 6 and 11 failures, respectively. Fig.~\ref{fig:vlm_prior_quality} compares the terrain information generated during re-querying. Qwen3.5-4B and InternVL3.5-4B introduce new terrain categories in 100\% and 98\% of their re-queries, respectively, compared with 77\% for Qwen3-VL-4B, whose remaining queries mainly repeat previously identified categories. Repeated predictions can leave uncertain regions unresolved, triggering additional queries. Across the three segmentation models, Qwen3-VL-4B requires 5.37 re-queries per run on average, compared to 1.28 for Qwen3.5-4B. Although its average inference latency is lower (2.08\,s vs. 3.45\,s), the higher number of re-queries offsets this advantage. InternVL3.5-4B exhibits greater variation between successive predictions, occasionally changing previous traversability estimates and assigning traversable labels to obstacles, resulting in navigation failures. Among the three VLMs, Qwen3.5-4B introduced new terrain categories frequently while changing existing priors less often.

\subsection{Effect of Previous Semantic Context}
\label{sec:abl_memory}
\begin{figure}
    \centering
    \includegraphics[width=\linewidth]{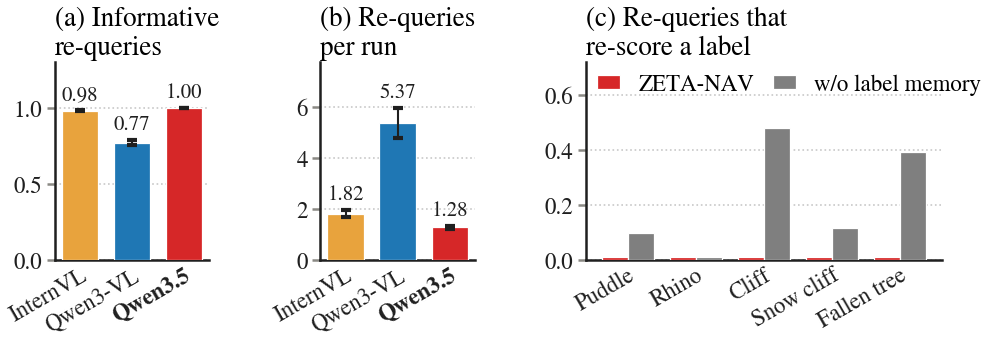}
    \caption{(a) Share of re-queries whose answer changed the label set, over runs with at least one re-query. (b) VLM re-queries per run after the mission start. (c) Share of re-queries whose answer changed the score of a label that was already in use.}
    \label{fig:vlm_prior_quality}
\end{figure}

With label memory, previously established priors are retained across re-queries, whereas without label memory, 20\% of re-queries on average modify existing priors, increasing to 48\% in the Cliff environment (Fig.~\ref{fig:vlm_prior_quality}). Runs without prior changes achieve 100\% success, compared with 90\% when at least one prior changes. In Snow cliff map, the score for \textit{snow} changes from 0.8 to 0.0 and then 0.5 without label memory, causing a collision with the ice wall. With label memory, the score remains unchanged and the vehicle reaches the goal. Label memory improves success from 147/150 to 150/150 runs.

\section{Conclusion}

We presented ZETA-NAV, a zero-shot traversability-aware navigation framework for off-road environments. It combines VLM-based terrain reasoning, open-vocabulary segmentation, and LiDAR costmaps, with uncertainty-driven re-querying to update the terrain representation only when needed. Across 150 trials in six simulation environments, ZETA-NAV achieved 100\% success, zero collisions and 0.95 VLM re-queries per run, reducing VLM re-queries by 90.2\% compared with fixed-interval querying. The ablations show that segmentation quality, VLM consistency, and retaining previous terrain priors all affect navigation success. In the real-world experiment, ZETA-NAV completed a 51\,m route without collision.

There are several directions for further investigation of ZETA-NAV. The current re-query mechanism detects regions that are not confidently assigned to the current terrain vocabulary. However, it cannot detect regions that are confidently assigned incorrect terrain categories or traversability priors by the VLM or segmentation model. Future work could therefore investigate mechanisms for detecting such confident but erroneous predictions. In addition, handling multiple unseen objects with conflicting traversability priors within the same planned path remains an open challenge. Finally, incorporating vehicle-specific traversability, where the same terrain may have different costs depending on the vehicle type and its capabilities, could further improve the generalization of ZETA-NAV.

\bibliographystyle{IEEEtran.bst}
\bibliography{IEEEabrv.bib,references.bib}

@INPROCEEDINGS{8460731,
  author={Fankhauser, Peter and Bjelonic, Marko and Dario Bellicoso, C. and Miki, Takahiro and Hutter, Marco},
  booktitle={IEEE International Conference on Robotics and Automation}, 
  title={{Robust Rough-Terrain Locomotion with a Quadrupedal Robot}}, 
  year={2018},
  pages={5761-5768},
  doi={10.1109/ICRA.2018.8460731}
}

@article{Ahtiainen,
author = {Ahtiainen, Juhana and Stoyanov, Todor and Saarinen, Jari},
title = {{Normal Distributions Transform Traversability Maps: LiDAR-Only Approach for Traversability Mapping in Outdoor Environments}},
journal = {Journal of Field Robotics},
volume = {34},
number = {3},
pages = {600-621},
doi = {https://doi.org/10.1002/rob.21657},
year = {2017}
}

@article{xue2023traversability,
author = {Xue, Hanzhang and Fu, Hao and Xiao, Liang and Fan, Yiming and Zhao, Dawei and Dai, Bin},
title = {{Traversability analysis for autonomous driving in complex environment: A LiDAR-based terrain modeling approach}},
journal = {Journal of Field Robotics},
volume = {40},
number = {7},
pages = {1779-1803},
doi = {https://doi.org/10.1002/rob.22209},
year = {2023}
}

@InProceedings{shaban2022semantic,
  title = 	 {{Semantic Terrain Classification for Off-Road Autonomous Driving}},
  author =       {Shaban, Amirreza and Meng, Xiangyun and Lee, JoonHo and Boots, Byron and Fox, Dieter},
  booktitle = 	 {Conference on Robot Learning},
  pages = 	 {619--629},
  year = 	 {2022}
}

@INPROCEEDINGS{jeon2024follow,
  author={Jeon, Yurim and Son, E In and Seo, Seung-Woo},
  booktitle={IEEE International Conference on Robotics and Automation}, 
  title={{Follow the Footprints: Self-supervised Traversability Estimation for Off-road Vehicle Navigation based on Geometric and Visual Cues}}, 
  year={2024},
  pages={1774-1780},
  doi={10.1109/ICRA57147.2024.10611198}
}

@ARTICLE{guan2022ga,
  author={Guan, Tianrui and Kothandaraman, Divya and Chandra, Rohan and Sathyamoorthy, Adarsh Jagan and Weerakoon, Kasun and Manocha, Dinesh},
  journal={IEEE Robotics and Automation Letters}, 
  title={{GA-Nav: Efficient Terrain Segmentation for Robot Navigation in Unstructured Outdoor Environments}}, 
  year={2022},
  volume={7},
  number={3},
  pages={8138-8145},
  doi={10.1109/LRA.2022.3187278}
}

@INPROCEEDINGS{viswanath2021offseg,
  author={Viswanath, Kasi and Singh, Kartikeya and Jiang, Peng and Sujit, P.B. and Saripalli, Srikanth},
  booktitle={IEEE International Conference on Automation Science and Engineering}, 
  title={{OFFSEG: A Semantic Segmentation Framework For Off-Road Driving}}, 
  year={2021},
  pages={354-359},
  doi={10.1109/CASE49439.2021.9551643}
}

@ARTICLE{seo2023learning,
  author={Seo, Junwon and Sim, Sungdae and Shim, Inwook},
  journal={IEEE Robotics and Automation Letters}, 
  title={{Learning Off-Road Terrain Traversability With Self-Supervisions Only}}, 
  year={2023},
  volume={8},
  number={8},
  pages={4617-4624},
  doi={10.1109/LRA.2023.3284356}
}

@ARTICLE{bu2025self,
  author={Bu, Yafeng and Sun, Zhenping and Li, Xiaohui and Zeng, Jun and Zhang, Xin and Shen, Hui},
  journal={IEEE Robotics and Automation Letters}, 
  title={{Self-Supervised Traversability Learning With Online Prototype Adaptation for Off-Road Autonomous Driving}}, 
  year={2025},
  volume={10},
  number={11},
  pages={11259-11266},
  doi={10.1109/LRA.2025.3606766}
}

@InProceedings{sterling,
  title = 	 {{STERLING: Self-Supervised Terrain Representation Learning from Unconstrained Robot Experience}},
  author =       {Karnan, Haresh and Yang, Elvin and Farkash, Daniel and Warnell, Garrett and Biswas, Joydeep and Stone, Peter},
  booktitle = 	 {Conference on Robot Learning},
  pages = 	 {2393--2413},
  year = 	 {2023},
}

@INPROCEEDINGS{vstrong,
  author={Jung, Sanghun and Lee, JoonHo and Meng, Xiangyun and Boots, Byron and Lambert, Alexander},
  booktitle={IEEE International Conference on Robotics and Automation}, 
  title={{V-STRONG: Visual Self-Supervised Traversability Learning for Off-road Navigation}}, 
  year={2024},
  pages={1766-1773},
  doi={10.1109/ICRA57147.2024.10611227}
}

@Article{wildvisual,
    author={Mattamala, Matias
    and Frey, Jonas
    and Libera, Piotr
    and Chebrolu, Nived
    and Martius, Georg
    and Cadena, Cesar
    and Hutter, Marco
    and Fallon, Maurice},
    title={{Wild Visual Navigation: Fast Traversability Learning via Pre-Trained Models and Online Self-Supervision}},
    journal={Autonomous Robots},
    year={2025},
    month={Jul},
    volume={49},
    number={3},
    pages={19},
    doi={10.1007/s10514-025-10202-x},
}

@INPROCEEDINGS{convoi,
  author={Sathyamoorthy, Adarsh Jagan and Weerakoon, Kasun and Elnoor, Mohamed and Zore, Anuj and Ichter, Brian and Xia, Fei and Tan, Jie and Yu, Wenhao and Manocha, Dinesh},
  booktitle={IEEE/RSJ International Conference on Intelligent Robots and Systems}, 
  title={{CoNVOI: Context-aware Navigation using Vision Language Models in Outdoor and Indoor Environments}}, 
  year={2024},
  pages={13837-13844},
  doi={10.1109/IROS58592.2024.10802716}
}

@InProceedings{radford2021learning,
  title = 	 {{Learning Transferable Visual Models From Natural Language Supervision}},
  author =       {Radford, Alec and Kim, Jong Wook and Hallacy, Chris and Ramesh, Aditya and Goh, Gabriel and Agarwal, Sandhini and Sastry, Girish and Askell, Amanda and Mishkin, Pamela and Clark, Jack and others},
  booktitle = 	 {International Conference on Machine Learning},
  pages = 	 {8748--8763},
  year = 	 {2021},
  volume = 	 {139},
}

@INPROCEEDINGS{luddecke2022image,
  author={Lüddecke, Timo and Ecker, Alexander},
  booktitle={IEEE/CVF Conference on Computer Vision and Pattern Recognition}, 
  title={{Image Segmentation Using Text and Image Prompts}}, 
  year={2022},
  pages={7076-7086},
  doi={10.1109/CVPR52688.2022.00695}
}

@INPROCEEDINGS{lai2024lisa,
  author={Lai, Xin and Tian, Zhuotao and Chen, Yukang and Li, Yanwei and Yuan, Yuhui and Liu, Shu and Jia, Jiaya},
  booktitle={IEEE/CVF Conference on Computer Vision and Pattern Recognition}, 
  title={{LISA: Reasoning Segmentation via Large Language Model}}, 
  year={2024},
  pages={9579-9589},
  doi={10.1109/CVPR52733.2024.00915}
}

@article{zhang2026evf,
title = {{EVF-SAM: Early Vision-Language Fusion for text-prompted Segment Anything Model}},
journal = {Image and Vision Computing},
volume = {173},
pages = {106028},
year = {2026},
doi = {https://doi.org/10.1016/j.imavis.2026.106028},
author = {Zhang, Yuxuan and Cheng, Tianheng and Zhu, Lianghui and Liu, Lei and Liu, Heng and Ran, Longjin and Chen, Xiaoxin and Liu, Wenyu and Wang, Xinggang},
}

@article{sahu2025anytraverse,
  title={{AnyTraverse: An off-road traversability framework with VLM and human operator in the loop}},
  author={Sahu, Sattwik and Singh, Agamdeep and Nambiar, Karthik and Saripalli, Srikanth and Sujit, PB},
  journal={arXiv preprint arXiv:2506.16826},
  year={2025}
}

@InProceedings{ren2023robots,
  title = 	 {{Robots That Ask For Help: Uncertainty Alignment for Large Language Model Planners}},
  author = {Ren, Allen Z and Dixit, Anushri and Bodrova, Alexandra and Singh, Sumeet and Tu, Stephen and Brown, Noah and Xu, Peng and Takayama, Leila and Xia, Fei and Varley, Jake and others},
  booktitle = 	 {Conference on Robot Learning},
  pages = 	 {661--682},
  year = 	 {2023},
}

@article{ren2024grounded,
  title={{Grounded-SAM: Assembling Open-World Models for Diverse Visual Tasks}},
  author={Ren, Tianhe and Liu, Shilong and Zeng, Ailing and Lin, Jing and Li, Kunchang and Cao, He and Chen, Jiayu and Huang, Xinyu and others},
  journal={arXiv preprint arXiv:2401.14159},
  year={2024}
}

@article{dolgov2010path,
author = {Dolgov, Dmitri and Thrun, Sebastian and Montemerlo, Michael and Diebel, James},
title ={{Path Planning for Autonomous Vehicles in Unknown Semi-structured Environments}},
journal = {International Journal of Robotics Research},
volume = {29},
number = {5},
pages = {485-501},
year = {2010},
doi = {10.1177/0278364909359210},
}

@Article{macenski2023regulated,
    author={Macenski, Steve and Singh, Shrijit and Mart{\'\i}n, Francisco and Gin{\'e}s, Jonatan},
    title={{Regulated Pure Pursuit for Robot Path Tracking}},
    journal={Autonomous Robots},
    year={2023},
    month={Aug},
    volume={47},
    number={6},
    pages={685-694},
    doi={10.1007/s10514-023-10097-6},
}

@misc{unreal,
  author       = {{Epic Games Inc.}},
  title        = {{Unreal Engine 5.4}},
  year         = {2024},
  howpublished = {\url{https://www.unrealengine.com}},
  note         = {{Game engine and real-time 3D simulation platform}},
}

@ARTICLE{rko-lio,
  author={Malladi, Meher VR and Guadagnino, Tiziano and Lobefaro, Luca and Stachniss, Cyrill},
  journal={IEEE Robotics and Automation Letters}, 
  title={{Robust Approach for LiDAR-Inertial Odometry Without Sensor-Specific Modeling}}, 
  year={2026},
  volume={11},
  number={6},
  pages={7420-7427},
  doi={10.1109/LRA.2026.3685966}
}

@ARTICLE{astrom2005advanced,
       author = {{Astrom}, Karl J. and {H{\"A}gglund}, Tore},
        title = {{Advanced PID Control}},
      journal = {IEEE Control Systems},
         year = 2006,
        month = jan,
       volume = {26},
       number = {1},
        pages = {98-101},
          doi = {10.1109/MCS.2006.1580160},
}

@ARTICLE{pan2022deep,
  author={Pan, Huihui and Hong, Yuanduo and Sun, Weichao and Jia, Yisong},
  journal={IEEE Transactions on Intelligent Transportation Systems}, 
  title={{Deep Dual-Resolution Networks for Real-Time and Accurate Semantic Segmentation of Traffic Scenes}}, 
  year={2023},
  volume={24},
  number={3},
  pages={3448-3460},
  doi={10.1109/TITS.2022.3228042}
}

@INPROCEEDINGS{goose,
  author={Mortimer, Peter and Hagmanns, Raphael and Granero, Miguel and Luettel, Thorsten and Petereit, Janko and Wuensche, Hans-Joachim},
  booktitle={IEEE International Conference on Robotics and Automation}, 
  title={{The GOOSE Dataset for Perception in Unstructured Environments}}, 
  year={2024},
  pages={14838-14844},
  doi={10.1109/ICRA57147.2024.10611298}
}

@misc{qwen3.5,
    title  = {{Qwen3.5: Towards Native Multimodal Agents}},
    author = {{Qwen Team}},
    month  = {February},
    year   = {2026},
    url    = {https://qwen.ai/blog?id=qwen3.5}
}

@inproceedings{carion2026sam,
 author = {Carion, Nicolas and Gustafson, Laura and Hu, Yuan-Ting and Debnath, Shoubhik and others},
 booktitle = {International Conference on Learning Representations},
 pages = {138846--138923},
 title = {{SAM 3: Segment Anything with Concepts}},
 volume = {2026},
 year = {2026}
}

@article{bai2025qwen3,
  title={{Qwen3-VL Technical Report}},
  author={Bai, Shuai and Cai, Yuxuan and Chen, Ruizhe and Chen, Keqin and Chen, Xionghui and Cheng, Zesen and others},
  journal={arXiv preprint arXiv:2511.21631},
  year={2025}
}

@article{wang2025internvl3,
  title={{InternVL3.5: Advancing Open-Source Multimodal Models in Versatility, Reasoning, and Efficiency}},
  author={Wang, Weiyun and Gao, Zhangwei and Gu, Lixin and Pu, Hengjun and Cui, Long and Wei, Xingguang and others},
  journal={arXiv preprint arXiv:2508.18265},
  year={2025}
}

\end{document}